\documentclass[runningheads]{llncs}

\usepackage{eccv}

\usepackage{eccvabbrv}

\usepackage{graphicx}
\usepackage{booktabs}

\usepackage[accsupp]{axessibility}  

\usepackage{tikz}
\usetikzlibrary{positioning,arrows.meta,calc}
 \usepackage{xcolor}
 \definecolor{qualOk}{RGB}{43,138,62}
 \definecolor{qualErr}{RGB}{201,42,42}

\usepackage{hyperref}
\hypersetup{hidelinks, colorlinks=false}

\usepackage{orcidlink}

\begin{document}

\title{JVC: Joint Vision Cross-Attention for Fine-Grained Badminton Stroke Recognition} 

\titlerunning{Joint Vision Cross-Attention for Badminton Stroke Recognition}

\author{Navneeth Dhamotharan\inst{1}\orcidlink{0009-0000-1786-5500} \and
Bin Han\inst{1}\orcidlink{0000-0002-5280-9456}}

\authorrunning{N. Dhamotharan, B.Han}

\institute{University of Washington \\
\email{\{nd17,bh193\}@uw.edu}\\}
\maketitle

\begin{abstract}


Badminton is one of the fastest racket sports, making fine-grained stroke recognition challenging due to rapid motion, brief contact events, and subtle differences between visually similar strokes. Existing RGB--pose methods often combine appearance and skeleton features only after substantial spatial or temporal aggregation, limiting pose-guided access to local visual evidence. We propose JVC, a Joint Vision Cross-Attention model in which joint-aligned skeleton tokens query spatial visual tokens frame by frame, allowing body-structured motion cues to guide visual feature selection. The fused representations are further refined through divided joint--time attention and aggregated using motion-aware temporal weighting. On FineBadminton-20K, JVC achieves 79.00\% eight-class stroke-recognition accuracy, outperforming the strongest RGB--pose fusion baseline by 1.76 percentage points and the strongest badminton-specific baseline by 3.14 points. These results demonstrate the effectiveness of joint-conditioned visual fusion for badminton stroke recognition.

\end{abstract}


\section{Introduction}
\label{sec:intro}


Computer vision has increasingly supported the analysis of sports videos, enabled by larger annotated datasets and stronger models. Badminton, however, remains a particularly challenging setting for fine-grained action recognition. Strokes often share similar preparation and follow-through patterns, while their most discriminative differences occur during a brief interval. Accurate recognition therefore requires jointly reasoning about body kinematics, temporal dynamics, and local visual evidence around the player and racket~\cite{he_finebadminton:_2025,tempose}.


Skeleton-based action recognition represents human motion through trajectories of body joints. Graph convolutional networks, such as ST-GCN~\cite{stgcn}, model the spatial and temporal structure of the human skeleton, while transformer-based architectures such as SkateFormer~\cite{skateformer} further decompose skeletal motion into specialized joint--temporal attention streams. Nevertheless, skeleton-only representations omit appearance cues that may be important when different strokes exhibit similar poses or when pose estimates are unreliable.


Existing RGB--pose models usually combine the two modalities through coarse fusion techniques. Early-fusion methods concatenate pose features with per-frame CNN embeddings before temporal modeling~\cite{resnet,lstm}. Token-fusion methods insert a pose representation among visual patch tokens in a video transformer~\cite{timesformer,transfomer}. Late-fusion methods encode RGB and skeleton inputs separately and combine their clip-level representations~\cite{conv3d}. These approaches incorporate both modalities, but do not explicitly allow individual body joints to select relevant local visual evidence before temporal aggregation. Badminton-specific methods such as BST~\cite{bst} and TemPose~\cite{tempose} effectively model structured pose, shuttle trajectory, or court context, but remain primarily skeleton- and context-driven rather than directly aligning joint motion with RGB appearance.


\begin{figure}[!t]
    \centering
    \includegraphics[width=\linewidth]{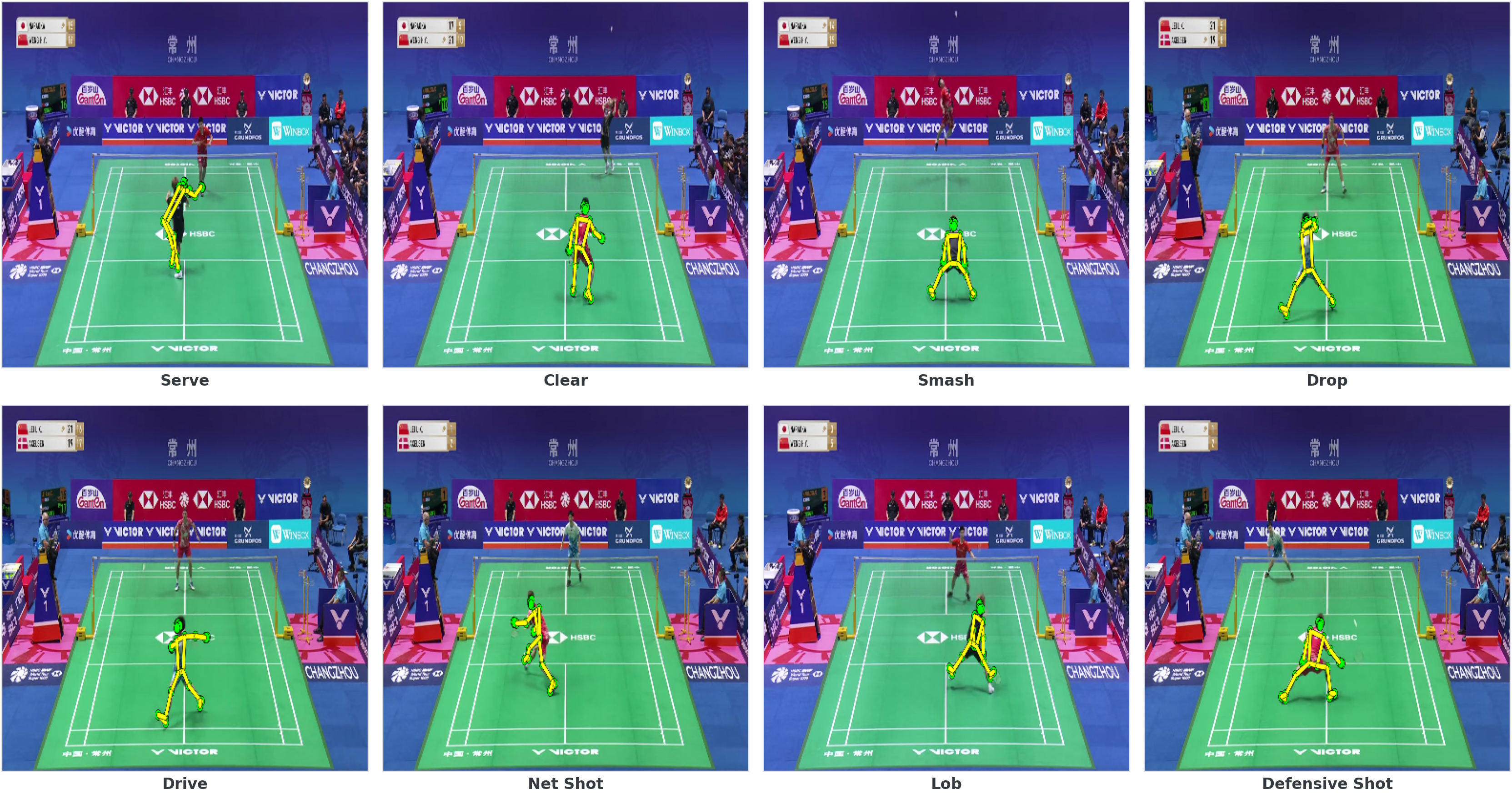}
    \caption{Representative examples of all 8  stroke classes in FineBadminton-20K. Yellow skeletons are overlaid only for visualization; JVC receives the RGB frames and extracted skeleton coordinates as separate inputs.}
    \label{fig:teaser}
\end{figure}

We propose \textbf{JVC}, a Joint Vision Cross-Attention model for frame-level RGB--skeleton fusion. JVC encodes skeleton motion using a four-stream SkateFormer-style encoder~\cite{skateformer} and extracts spatial visual tokens using a Conv3D backbone~\cite{conv3d}. At each frame, skeleton joint tokens query visual patch tokens through cross-attention, allowing body-structured motion cues to guide the selection of local appearance features. On FineBadminton-20K~\cite{he_finebadminton:_2025}, JVC achieves 79.00\% stroke-type accuracy, outperforming the strongest fusion baseline by 1.76 percentage points and the strongest badminton-specific baseline by 3.14 percentage points. Our main contributions are:
\begin{itemize}
    \item We introduce a joint-to-vision cross-attention method that uses individual skeleton joints to query aligned visual patches in each frame.
    \item We develop a motion-weighted temporal readout that combines skeleton-motion pooling with temporal max pooling to emphasize discriminative moments.
    \item We conduct an evaluation against early-, token-, and late-fusion architectures as well as badminton-specific baselines, demonstrating the effectiveness of joint-conditioned visual fusion for fine-grained stroke recognition.
\end{itemize}


\section{Related Work} \label{sec:Related Work}


\paragraph{Fine-grained badminton understanding.} FineBadminton-20K~\cite{he_finebadminton:_2025} provides hit-level annotations for fine-grained badminton video understanding across eight stroke classes. The benchmark highlights the difficulty of distinguishing strokes that share similar preparation and follow-through patterns, with discriminative evidence often concentrated around a brief contact interval. Badminton-specific models therefore commonly exploit structured motion and domain knowledge. BST~\cite{bst} combines skeleton features with shuttle trajectory and court position, while TemPose~\cite{tempose} models temporal dynamics through joint and bone representations. These methods demonstrate the value of pose and badminton-specific context, but do not directly align skeletal motion with local RGB appearance.

\paragraph{Skeleton-based action recognition.} Skeleton-based action recognition represents human motion through the spatial and temporal relationships among body joints. ST-GCN~\cite{stgcn} models the skeleton as a spatio-temporal graph, establishing a widely used foundation for pose-based action recognition. More recent transformer architectures, such as SkateFormer~\cite{skateformer}, organize attention into specialized skeletal-temporal branches that capture different combinations of joint relationships and motion ranges. Such structured representations are well suited to badminton, where subtle differences in arm, trunk, and foot movement can distinguish visually similar strokes. Nevertheless, skeleton-only models omit appearance cues around the player, racket, and surrounding scene and remain sensitive to pose-estimation errors.


\paragraph{RGB--pose fusion for action recognition.} RGB video models, including spatio-temporal convolutional networks~\cite{conv3d} and video transformers such as TimeSformer~\cite{timesformer}, learn appearance and motion directly from image sequences. Multimodal models commonly incorporate pose through early feature concatenation, pose-token insertion, or late fusion of independently encoded clip representations. Although these strategies combine RGB and skeletal information, they typically fuse the modalities globally rather than allowing individual joint representations to retrieve relevant spatial visual evidence.


\paragraph{Innovation.} JVC addresses this limitation through frame-level joint-to-vision cross-attention. Joint-aligned skeleton tokens serve as queries over spatial visual tokens, enabling body-structured motion cues to guide visual feature selection before temporal aggregation. This design connects structured skeleton modeling with local RGB evidence for fine-grained badminton stroke recognition.


\section{Method} \label{sec:method}

This section describes the input representation, the proposed JVC architecture, and the training protocol used for JVC and the fusion baselines.

\subsection{Dataset and Input Representation} \label{sec:dataset}

Each example is a hit-level clip from FineBadminton-20K
\cite{he_finebadminton:_2025}. We use the merged English annotation list, which contains 20,757 clips across eight stroke classes. The clips are partitioned into 14,503 training examples, 1,987 validation examples and 4,266 test examples. For each clip, we uniformly sample \(T=16\) frames and resize each RGB frame to \(H=W=224\). The resulting RGB input is denoted by $\mathbf{C} \in \mathbb{R}^{T \times H \times W \times 3}$. We use MediaPipe~\cite{mediapipe} to extract \(J=33\) body joints from each
frame. The corresponding skeleton sequence is $\mathbf{S} \in \mathbb{R}^{T \times J \times 3}$,  where each joint is represented by its three coordinate values. We use
class-balanced sampling during training to reduce the effect of class imbalance.



\begin{figure}[t]
    \centering
    \resizebox{\linewidth}{!}{
\input{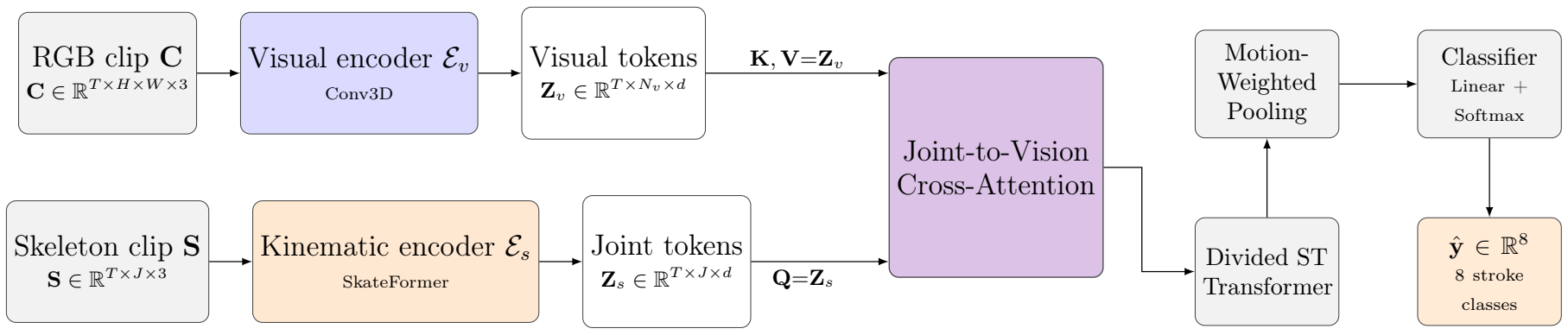}
\begin{tikzpicture}[node distance=0.95cm and 0.62cm]

  \node[input, minimum width=2.35cm] (vin) {RGB clip $\mathbf{C}$\\[-1pt]{\footnotesize $\mathbf{C}\in\mathbb{R}^{T{\times}H{\times}W{\times}3}$}};
  \node[input, minimum width=2.35cm, below=of vin] (sin) {Skeleton clip $\mathbf{S}$\\[-1pt]{\footnotesize $\mathbf{S}\in\mathbb{R}^{T{\times}J{\times}3}$}};

  \node[encoder=orange!18] (es) [right=of sin] {Kinematic encoder $\mathcal{E}_s$\\[-1pt]{\scriptsize SkateFormer}};
  \node[encoder] (ev) [right=of vin] {Visual encoder $\mathcal{E}_v$\\[-1pt]{\scriptsize Conv3D}};

  \node[tokens, minimum width=2.0cm, right=of ev] (zv) {Visual tokens\\[-1pt]{\footnotesize $\mathbf{Z}_v\in\mathbb{R}^{T{\times}N_v{\times}d}$}};
  \node[tokens, minimum width=2.0cm, right=of es] (zs) {Joint tokens\\[-1pt]{\footnotesize $\mathbf{Z}_s\in\mathbb{R}^{T{\times}J{\times}d}$}};

  \coordinate (tokenout) at ($(zv.east)!0.5!(zs.east)$);

  \path let \p1=(zv.east), \p2=(zs.east),
      \n1={abs(\y1-\y2)+0.45cm} in
    node[jvc, minimum height=\n1] (fuse)
      at ($(tokenout)+(3.85cm,0)$)
      {Joint-to-Vision\\Cross-Attention};

  \tikzset{
    headcell/.style={
      draw=black!75, line width=0.35pt, rounded corners=4pt,
      minimum width=2.05cm, text width=1.85cm, minimum height=1.55cm,
      align=center, font=\rmfamily\normalsize, anchor=center
    }
  }
  \def\headgx{3.2cm}
  \def\headgy{2.7cm}
  \coordinate (poolc) at ($(fuse.east)+(2.35cm,1.2cm)$);
  \coordinate (clfc)  at ($(poolc)+(\headgx,0)$);
  \coordinate (stc)   at ($(poolc)+(0,-\headgy)$);
  \coordinate (outc)  at ($(clfc)+(0,-\headgy)$);
  \node[headcell, fill=gray!10] (pool) at (poolc) {Motion-Weighted Pooling};
  \node[headcell, fill=gray!10] (clf)  at (clfc)
    {Classifier\\[-1pt]{\scriptsize Linear + Softmax}};
  \node[headcell, fill=gray!10] (st)   at (stc) {Divided ST\\Transformer};
  \node[headcell, fill=orange!16] (out) at (outc)
    {$\hat{\mathbf{y}}\in\mathbb{R}^{8}$\\[-1pt]{\scriptsize 8 stroke classes}};

  \draw[arr] (vin) -- (ev);
  \draw[arr] (sin) -- (es);
  \draw[arr] (ev) -- (zv);
  \draw[arr] (es) -- (zs);

  \draw[arr] (zv.east) -- node[arrlabel, above, pos=0.5] {$\mathbf{K},\mathbf{V}{=}\mathbf{Z}_v$}
    (fuse.west |- zv.east);
  \draw[arr] (zs.east) -- node[arrlabel, below, pos=0.38, yshift=-2pt] {$\mathbf{Q}{=}\mathbf{Z}_s$}
    (fuse.west |- zs.east);

  \draw[arr] (fuse.east) -- ++(0.55,0) |- (st.west);
  \draw[arr] (st.north) -- (pool.south);
  \draw[arr] (pool.east) -- (clf.west);
  \draw[arr] (clf.south) -- (out.north);

\end{tikzpicture}
    }
    \caption{\textbf{Overview of JVC.}
    The RGB clip \(\mathbf{C}\) and skeleton sequence \(\mathbf{S}\) are encoded into spatial visual tokens \(\mathbf{Z}_v\) and joint-aligned skeleton tokens \(\mathbf{Z}_s\), respectively. At each frame, skeleton tokens query visual tokens through joint-to-vision cross-attention. The resulting joint-conditioned features are refined by divided joint-time attention and summarized using motion-weighted mean pooling and temporal max pooling for eight-way stroke classification.}
    \label{fig:jvc}
\end{figure}

\subsection{JVC Architecture} \label{sec:arch}

Figure~\ref{fig:jvc} presents the JVC architecture. It consists of an RGB encoder, a skeleton encoder, frame-level joint-to-vision cross-attention, divided joint-time refinement, and motion-aware temporal aggregation.

\paragraph{RGB and skeleton encoding.}
A spatio-temporal Conv3D encoder~\cite{conv3d} maps the RGB clip to $\mathbf{Z}_v = E_v(\mathbf{C}) \in \mathbb{R}^{T \times N_v \times d}$,  where \(N_v=8\) denotes the number of spatial visual tokens per frame and \(d=128\) is the feature dimension. A SkateFormer-style skeleton encoder~\cite{skateformer} maps the skeleton sequence to $\mathbf{Z}_s = E_s(\mathbf{S}) \in \mathbb{R}^{T \times J \times d}$.  Each element \(\mathbf{Z}_{s,t,j}\) is a joint-aligned skeleton token that represents joint \(j\) at frame \(t\), contextualized by the other joints and frames in the clip.

\paragraph{Joint-to-vision cross-attention.}
The central component of JVC uses the skeleton tokens as queries over the spatial visual tokens. For each frame \(t\), after $2{\times}2$ pooling of $\mathbf{Z}_{v,t}$ to $N_v'{=}9$,  we compute
\begin{equation}
    \begin{aligned}
        \mathbf{Q}_t = \mathbf{Z}_{s,t}\mathbf{W}_Q,\;
        \mathbf{K}_t = \mathbf{Z}_{v,t}\mathbf{W}_K,\;
        \mathbf{V}_t = \mathbf{Z}_{v,t}\mathbf{W}_V, \\
        \mathbf{A}_t = \operatorname{softmax}_{N_v}
                \left(\frac{\mathbf{Q}_t\mathbf{K}_t^\top}{\sqrt{d}}\right),\;
        \mathbf{Z}_{f,t} = \mathbf{Z}_{s,t} +\mathbf{A}_t\mathbf{V}_t .
    \end{aligned}
    \label{eq:cross_attention}
\end{equation}
Here, \(\mathbf{A}_t \in \mathbb{R}^{J \times N_v}\) contains the attention weights from each skeleton joint to the \(N_v\) visual locations in frame \(t\). Consequently, $\mathbf{Z}_f \in \mathbb{R}^{T \times J \times d}$ contains one joint-conditioned visual representation for each joint and frame. 

The output $\mathbf{Z}_f\!\in\!\mathbb{R}^{T\times J\times d}$ preserves the joint-token layout, with each joint token enriched by frame-local visual evidence. We concatenate $\mathbf{Z}=[\mathbf{Z}_f;\tilde{\mathbf{Z}}_v]\in\mathbb{R}^{T\times(J+N_v')\times d}$ and refine $\mathbf{Z}$ with spatial multi-head self-attention over tokens, then temporal over frames ~\cite{transfomer,timesformer}.

For readout, we average all tokens within each frame to get a per-frame vector $\mathbf{h}t$, and compute temporal motion weights from skeleton motion magnitude, specifically
$s_t=\max_j\|\Delta\mathbf{j}_{t,j}\|_2$,
$\mathbf{w}=\mathrm{softmax}_t(s)$,
and
$\mathbf{f}=\big[\sum_t w_t\mathbf{h}_t\,\Vert\,\max_t\mathbf{h}_t\big]$
before linear classification.

\subsection{Training Details}
\label{sec:experiment}

We train the model using cross-entropy loss for eight-way stroke classification. Training uses a batch size of 4 with gradient accumulation over four steps, giving an effective batch size of 16. We optimize the model using AdamW~\cite{adamw} with a base learning rate of \(10^{-4}\), separate learning-rate multipliers for the Conv3D and skeleton encoders, cosine annealing with warm restarts, and label smoothing of 0.1. Video augmentations include horizontal flipping, random affine transformations, color jitter, and random erasing. The JVC vision encoder is initialized from the trained Conv3D baseline checkpoint.

\section{Results} \label{sec:results}

We report eight-class stroke-recognition accuracy on the FineBadminton-20K test set. We summarize the results through three main takeaways.

\subsection{(T1) JVC Achieves the Highest Test Accuracy}
\label{sec:fusion_results}

Table~\ref{tab:main_results} compares JVC with RGB--pose fusion models and badminton-specific structured-motion baselines. JVC achieves an accuracy of 79.00\%, outperforming the strongest fusion baseline, Conv3D, by 1.76 percentage points. It also exceeds CNN-LSTM and TimeSformer by 14.58 and 17.77 points, respectively. The improvement over Conv3D provides the most direct comparison, as both methods use RGB and pose. These results indicate that frame-level joint-conditioned visual fusion is more effective than the evaluated pose-conditioning strategy.

\begin{table}[h]
  \small
  \centering
  \setlength{\tabcolsep}{6pt}
    \caption{\textbf{Test accuracy on FineBadminton-20K.}
  JVC and the RGB--pose fusion baselines share the same split, random seed, pose extractions, frame-sampling strategy, and evaluation protocol. Re-implemented badminton-specific baselines follow their original input conventions where applicable. $\ddagger$ denotes shuttle-trajectory or court-position annotations beyond player skeletons.}



  \begin{tabular}{@{}lp{0.52\linewidth}c@{}}
    \toprule
    \textbf{Method} & \textbf{Input and fusion design} & \textbf{Acc. (\%)} \\
    \midrule
    \multicolumn{3}{@{}l}{\textit{Badminton-specific baselines}} \\
    BST~\cite{bst}
      & Joints, bones, shuttle$\ddagger$, and court position$\ddagger$
      & 75.86 \\
    TemPose-V~\cite{tempose}
      & Joint and bone representations
      & 50.09 \\
    ST-GCN~\cite{stgcn}
      & Two-player COCO-17 skeletons
      & 63.20 \\
    \midrule
    \multicolumn{3}{@{}l}{\textit{RGB--pose fusion models}} \\
    CNN-LSTM~\cite{resnet,lstm}
      & Early RGB--pose fusion
      & 64.42 \\
    Conv3D~\cite{conv3d}
      & Pose-conditioned 3D convolution
      & 77.24 \\
    TimeSformer~\cite{timesformer}
      & Pose-token fusion
      & 61.23 \\
    \textbf{JVC (ours)}
      & Joint-to-vision cross-attention
      & \textbf{79.00} \\
    \bottomrule
  \end{tabular}
  \label{tab:main_results}
\end{table}

JVC also obtains higher accuracy than the re-implemented badminton-specific baselines. In particular, it exceeds BST by 3.14 percentage points, although BST additionally uses shuttle-trajectory and court-position annotations. Conv3D already improves over BST by 1.38 points, and JVC provides a further
1.76-point improvement over Conv3D. Together, these results show that RGB appearance contributes information beyond structured skeleton motion and that JVC more effectively combines the two modalities under the evaluated setting.

\begin{figure*}[h]
  \centering
  \includegraphics[width=0.70\textwidth]{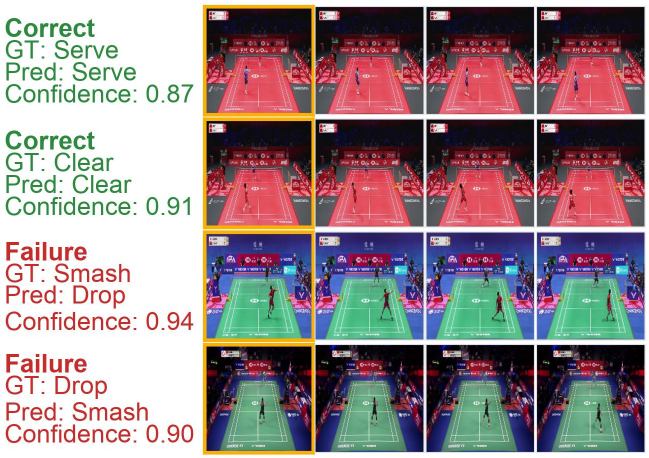}
  \caption{\textbf{Representative JVC predictions.} Each example shows four uniformly sampled frames from one hit clip. Correct and incorrect predictions are indicated in green and red, respectively. The examples illustrate successful recognition across multiple stroke classes as well as confusions between visually similar strokes.}
  \label{fig:qualitative}
\end{figure*}

Figure~\ref{fig:qualitative} presents representative predictions. Successful examples generally contain distinctive body orientation and swing progression across the sampled frames. Errors occur primarily between visually similar classes. 
For example, smash and drop strokes can exhibit similar preparation and follow-through from the broadcast viewpoint, while their most discriminative evidence may be confined to a brief contact interval that is not well represented by uniform frame sampling. These examples motivate the future directions discussed in Sec.~\ref{sec:limitations}.

\subsection{(T2) Serve Recognition Dominates JVC Performance}
\label{sec:per_class_results}

Per-class test accuracy is highest on Serve (96.8\%), with strong performance on Clear (84.2\%), Smash (82.6\%), Net Shot (85.0\%), and Lob (79.5\%). Drive (63.3\%) and Defensive Shot (73.5\%) remain the most challenging categories, while Drop is the weakest overall at 56.9\%.
These results show that JVC handles most strokes well, though subtle, data-scarce classes (Drop, Drive) remain challenging even with task-specific modeling and pose features.



\subsection{(T3) Zero-Shot Vision-Language Models Remain Near Chance}
\label{sec:vlm_results}

We additionally evaluate zero-shot vision-language models using the same sampled frames, nine-class (incl. Other) label set, and prompt. For each model, we compare RGB-only input with pose-augmented input, which appends a per-frame MediaPipe landmark sequence in text along with RGB frames. Chance accuracy for this task is 11.11\%.

Qwen3-VL achieves 12.52\% accuracy with RGB-only input and 13.27\% with pose-augmented input, an improvement of 0.75 percentage points. GPT-5.6 Luna decreases from 16.57\% to 14.51\%, a decrease of 2.06 points. 
These results suggest that pose augmented text alone are insufficient for zero-shot recognition of fine-grained badminton strokes and that task-specific temporal modeling remains important.




\section{Limitations and Future Directions} \label{sec:limitations}

Fine-grained badminton stroke recognition remains challenging because identity depends on motion, contact, and differences in preparation and follow-through. 

Our results indicate that intersection between RGB and skeleton representations matters: frame-level joint-to-vision cross-attention outperforms the evaluated fusion baselines, while zero-shot VLMs provide limited gains.

Several limitations remain. First, JVC depends on estimated skeletons and is prone to pose errors from rapid motion, occlusion, and low resolution. Second, uniform sampling may miss the brief, discriminative contact interval. Third, class imbalance may weaken performance on rare strokes. 
Finally, evaluation is limited to a single dataset and test split.

Future work could start with alternative pose estimators and datasets to test generalization, alongside different RGB–skeleton fusion mechanisms and auxiliary supervision from shuttle paths and court position.

\newpage
%
%
\bibliographystyle{splncs04}
\bibliography{main}
\end{document}